\pdfoutput=1
\documentclass[10pt,twocolumn,letterpaper]{article}
\usepackage[pagenumbers]{cvpr}

\usepackage{microtype}
\usepackage{array,tabularx,colortbl,multirow,placeins}
\usepackage{bm}

\renewcommand{\paragraph}[1]{\vspace{.25em}\noindent\textbf{#1.}}
\AtBeginDocument{%
  \setlength{\abovedisplayskip}{5pt plus 1.5pt minus 1.5pt}%
  \setlength{\belowdisplayskip}{5pt plus 1.5pt minus 1.5pt}%
}

\newcommand{\method}{CapKV\xspace}
\newcommand{\R}{\mathbb{R}}

\providecommand{\pending}{\textcolor{gray}{\textemdash}}
\newcolumntype{Y}{>{\raggedright\arraybackslash}X}

\definecolor{cvprblue}{rgb}{0.21,0.49,0.74}
\usepackage[breaklinks,colorlinks,allcolors=cvprblue]{hyperref}
\hypersetup{pdfkeywords={streaming video understanding, on-demand memory routing, visual memory, key-value cache, coarse-to-fine retrieval}}

\title{CapKV: Caption-Indexed Sparse Visual KV Memory\\ for Streaming Video Understanding}
\author{Chaohong Guo \qquad Chuming Li}

\begin{document}
\twocolumn[{%
  \maketitle
  \vspace{-1.2em}
  \begin{minipage}{\textwidth}
    \centering
    \captionsetup{type=figure}
    \includegraphics[trim=0 10 0 10,clip,width=0.88\linewidth]{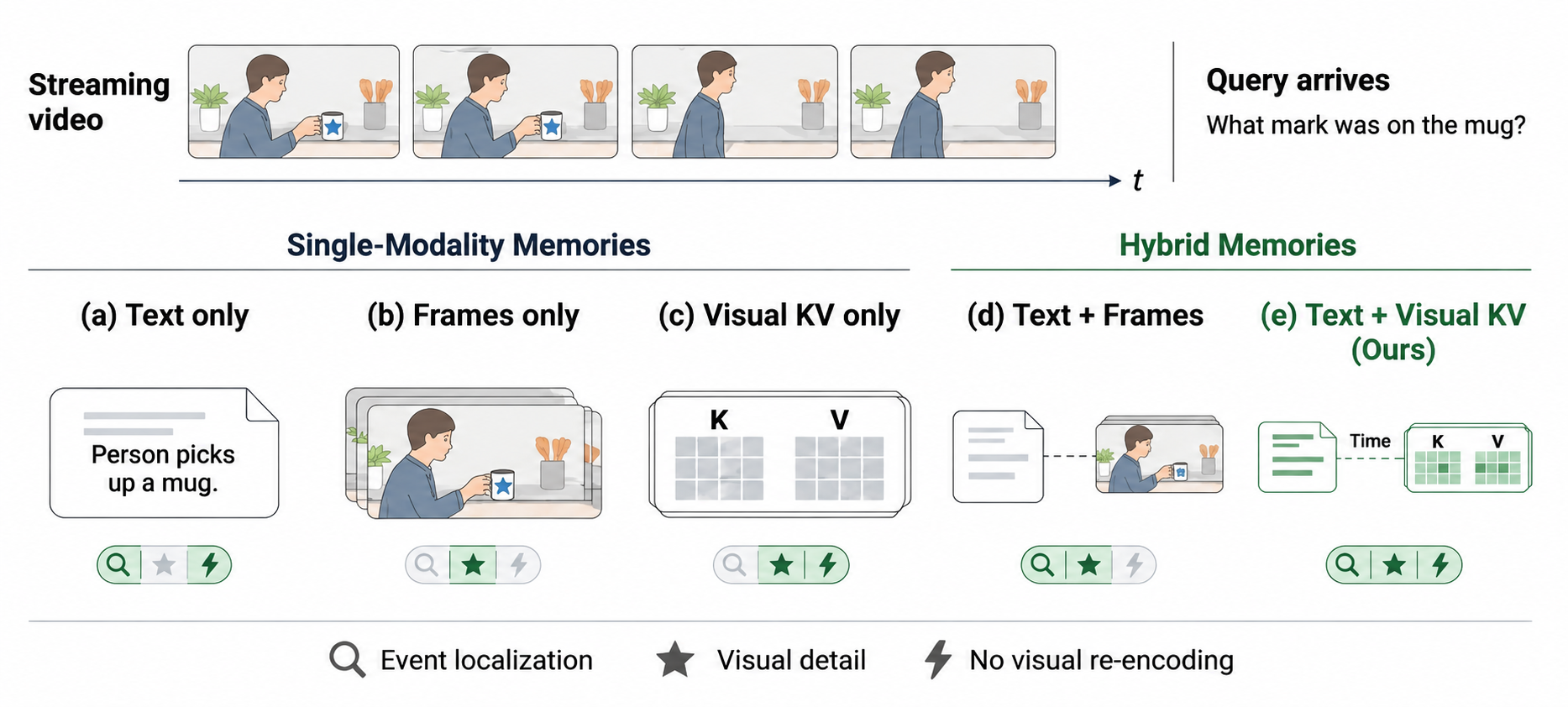}
    \caption{\textbf{Comparison of historical memory paradigms for streaming video understanding.} By query arrival, the target mug has left the recent view, and answering ``What mark was on the mug?'' requires \textbf{event localization}, \textbf{visual detail}, and \textbf{no visual re-encoding} simultaneously: (a) \textbf{Text only} locates when the mug was picked up without re-encoding, yet omits local details not anticipated during captioning; (b) \textbf{Frames only} preserves raw pixels, yet lacks explicit event indexing and requires query-time visual re-encoding and LLM prefill; (c) \textbf{Visual KV only} enables cache-prefix reuse without re-encoding, yet lacks high-level event boundaries to anchor long streams; (d) \textbf{Text + Frames} pairs text localization with raw frames, yet still incurs query-time visual re-encoding and prefill; (e) \textbf{Text + Visual KV (\method, Ours)} uses timestamped captions to bound candidate intervals and matches question queries ($Q$) against archived visual keys ($K$) to reuse precomputed sparse KV states directly as a cache prefix.}
    \label{fig:concept}
  \end{minipage}\par\medskip
}]

\begin{abstract}
Streaming video models must archive past observations before seeing future questions. Single-modality memories struggle to satisfy event localization, visual fidelity, and query-time reuse simultaneously: text memory locates events yet omits fine-grained visual attributes not anticipated during captioning, whereas visual key-value (KV) caches support prefix reuse yet lack high-level event boundaries. Hybrid designs pairing text with raw frames still require visual re-encoding and language-model prefill upon retrieval. We present \textbf{\method}, a training-free framework linking periodic timestamped captions with layer-wise sparse visual KV states in a single frozen vision-language model. During ingestion, \method maintains a sliding recent buffer while archiving timestamped captions alongside sparse decoder K/V states selected via pre-rotary position embedding (pre-RoPE) key clustering. At query arrival, an on-demand router checks the question's temporal scope and recent buffer, answering directly from recent frames when sufficient. When lookback is required, \method matches question terms against captions to isolate candidate intervals, then ranks frames via caption-conditioned pre-RoPE query-key similarity. Selected sparse KV states retain their original streaming multimodal RoPE coordinates as a cache prefix ahead of recent frames, captions, and the question, reaching 67.2\% on OVO-Bench and 84.0\% on StreamingBench RTVU with $5.9\times$ KV compression.
\end{abstract}

\section{Introduction}
\label{sec:intro}

Streaming video understanding requires answering questions about ongoing states or past events as frames arrive continuously under causal constraints. SimpleStream~\cite{simplestream} shows that a frozen vision-language model (VLM) resolves many real-time perception queries from a short window of recent frames. When a question instead refers to an event that left the view minutes earlier (\eg, ``What mark was on the mug?'' in \cref{fig:concept}), historical memory must satisfy three requirements at once: \textbf{event localization} to bound when the target interaction occurred, \textbf{visual detail} to preserve fine-grained attributes whose relevance emerges only at query time, and \textbf{reuse without visual re-encoding} to avoid running vision-encoder (ViT) passes and language-model prefill on retrieved raw images.

Single-modality streaming memories fall short on at least one axis (\cref{fig:concept}a--c). \textit{Text-only memory} (\eg, D-HSM~\cite{dhsm}, \cref{fig:concept}a) converts observations into structured text or timestamped captions without query-time visual re-encoding, yet question-agnostic captioning is lossy and routinely drops local attributes such as a symbol on a mug. \textit{Frame or token buffers} (\cref{fig:concept}b) keep pixel detail via keyframes, yet lack explicit semantic event boundaries and incur ViT and LLM prefill cost at query time, while aggressive token compression~\cite{he2024malmm,zhang2025flashvstream,xie2026fluxmem} risks smoothing away subtle spatial cues. \textit{Visual KV memory} (\eg, ReKV~\cite{rekv}, StreamMem~\cite{streammem}, FlexMem~\cite{flexmem}, \cref{fig:concept}c) archives decoder key-value states for direct prefix reuse, yet without high-level event intervals, global matching over long streams is easily distracted by visually similar background frames.

Recent hybrid memories combine language and vision: ProVideLLM~\cite{chatterjee2025providellm} interleaves narrated text with short-term visual tokens, OASIS~\cite{liang2026oasis} links online event summaries with keyframes for on-demand lookup, and the offline method DrVideo~\cite{ma2025drvideo} locates keyframes from coarse text documents. While \textit{Text + Frames} (\cref{fig:concept}d) pairs text localization with raw pixels, retrieving historical images at query time still requires fresh ViT encoding and LLM prefill.

We propose \textbf{\method}, a training-free framework pairing timestamped captions with sparse visual KV states (\textit{Text + Visual KV}, \cref{fig:concept}e) in a single frozen VLM. Alongside a sliding recent buffer $\mathcal{R}_\tau$, \method accumulates periodic caption memory $\mathcal{T}_\tau$ for event indexing and a layer-wise sparse visual KV archive $\mathcal{H}_\tau$ built by clustering pre-rotary position embedding (pre-RoPE) keys while keeping a compact key index on the GPU. Our contributions are threefold:
\begin{itemize}
\item \textbf{On-Demand Memory Routing.} Before inspecting options, \method checks the question's temporal scope against $\mathcal{R}_\tau$, keeping queries answerable from current observations on a recent-only path to prevent historical interference.
\item \textbf{Coarse-to-Fine Dual-Memory Retrieval.} When lookback is needed, lexical matching over causal captions $\mathcal{T}_\tau^-$ bounds candidate intervals $\mathcal{F}_q$, within which caption-conditioned grouped pre-RoPE queries $\bar{Q}$ score on-device pre-RoPE visual index keys $\bar{K}$ to select key frames.
\item \textbf{Original-Coordinate Sparse KV Prefix Reuse.} Selected sparse K/V tensors retain their original streaming multimodal RoPE (mRoPE) coordinates as a cached prefix, while recent frames, retrieved captions, and the question form a position-shifted suffix for single-pass answering without historical image re-encoding or key re-rotation.
\end{itemize}

On OVO-Bench~\cite{ovo} with Qwen3-VL-8B, \method reaches 67.2\% overall accuracy, improving Backward tracing by +8.7 points over four-frame SimpleStream while preserving 81.6\% Real-Time accuracy and surpassing same-backbone D-HSM and ReKV. On StreamingBench~\cite{streamingbench} real-time visual understanding (RTVU), \method achieves 84.0\% overall with Qwen3-VL-8B and 83.4\% with Qwen2.5-VL-7B, compressing archived visual KV states by $5.9\times$ and triggering lookback on only 13.4\% of OVO-Bench queries.

\section{Related Work}
\label{sec:related}

\paragraph{Streaming Video Understanding}
Streaming video understanding extends offline video analysis to causal visual streams, requiring models to maintain historical context while responding promptly to user queries. VideoLLM-online~\cite{chen2024videollmonline} introduces temporally aligned training and inference for continuous video dialogue, while MA-LMM~\cite{he2024malmm} and StreamChat~\cite{xiong2025streamchat} incorporate online memory banks and hierarchical context management for long-horizon multi-round interaction. Recent studies also investigate proactive response timing: Dispider~\cite{qian2025dispider} disentangles perception, decision, and reaction; StreamMind~\cite{ding2025streammind} triggers cognition via event gating; StreamBridge~\cite{wang2025streambridge} couples memory compression with lightweight activation; and QueryStream~\cite{zhang2026querystream} unifies query-aware visual pruning with proactive responses. Benchmark suites reflect diverse temporal evidence demands, with OVO-Bench~\cite{ovo} evaluating backward tracing, real-time perception, and forward active responding, and StreamingBench~\cite{streamingbench} assessing continuous visual understanding across fine-grained perceptual and reasoning tasks. In offline video temporal grounding, recent methods improve moment localization by arranging clips into spatial grids~\cite{guo2026t2sgrid} or constraining chain-of-thought reasoning with progressive timestamp anchors~\cite{guo2025tartvg,guo2026tar}; streaming settings instead require causal online indexing without access to future frames. Complementary to studies on when to initiate proactive replies, our work focuses on evidence access once a query arrives: deciding whether recent observations suffice and selectively retrieving historical states only on demand.

\paragraph{Streaming Video Memory}
Prior work mitigates growing context cost through both memory compression and selective retrieval. At the visual feature and token level, MA-LMM~\cite{he2024malmm} maintains visual and query banks, Flash-VStream~\cite{zhang2025flashvstream} decouples temporal context aggregation from spatial detail enhancement, and FluxMem~\cite{xie2026fluxmem} compresses visual tokens via temporal filtering and spatial consolidation. Hybrid language-vision memories combine high-level semantics with visual grounding: ProVideLLM~\cite{chatterjee2025providellm} interleaves verbalized long-term observations with short-term visual tokens, and OASIS~\cite{liang2026oasis} organizes online event hierarchies linking text summaries to raw keyframes for on-demand lookup; in an offline setting, DrVideo~\cite{ma2025drvideo} similarly uses coarse text documents to locate keyframes for iterative refinement, though over complete videos rather than causal streams. At the decoder-state level, ReKV~\cite{rekv} archives and retrieves streaming visual KV caches using internal attention representations, FlexMem~\cite{flexmem} studies compressed KV writing and memory reading, and StreamMem~\cite{streammem} employs query-agnostic proxy queries to maintain a fixed-budget KV cache via pruning and merging. Building on these directions, \method couples on-demand routing, caption-interval coarse localization, caption-conditioned pre-RoPE $Q\text{--}K$ frame ranking, and original-coordinate sparse KV prefix reuse. Timestamped captions serve as a lightweight temporal index, whereas fine-grained visual details omitted during captioning are supplied without image re-encoding by archived sparse KV states.

\section{CapKV: Dual-Memory Accumulation and On-Demand Prefix Reuse}
\label{sec:method}

\begin{figure*}[t]
\centering
\includegraphics[width=0.92\textwidth]{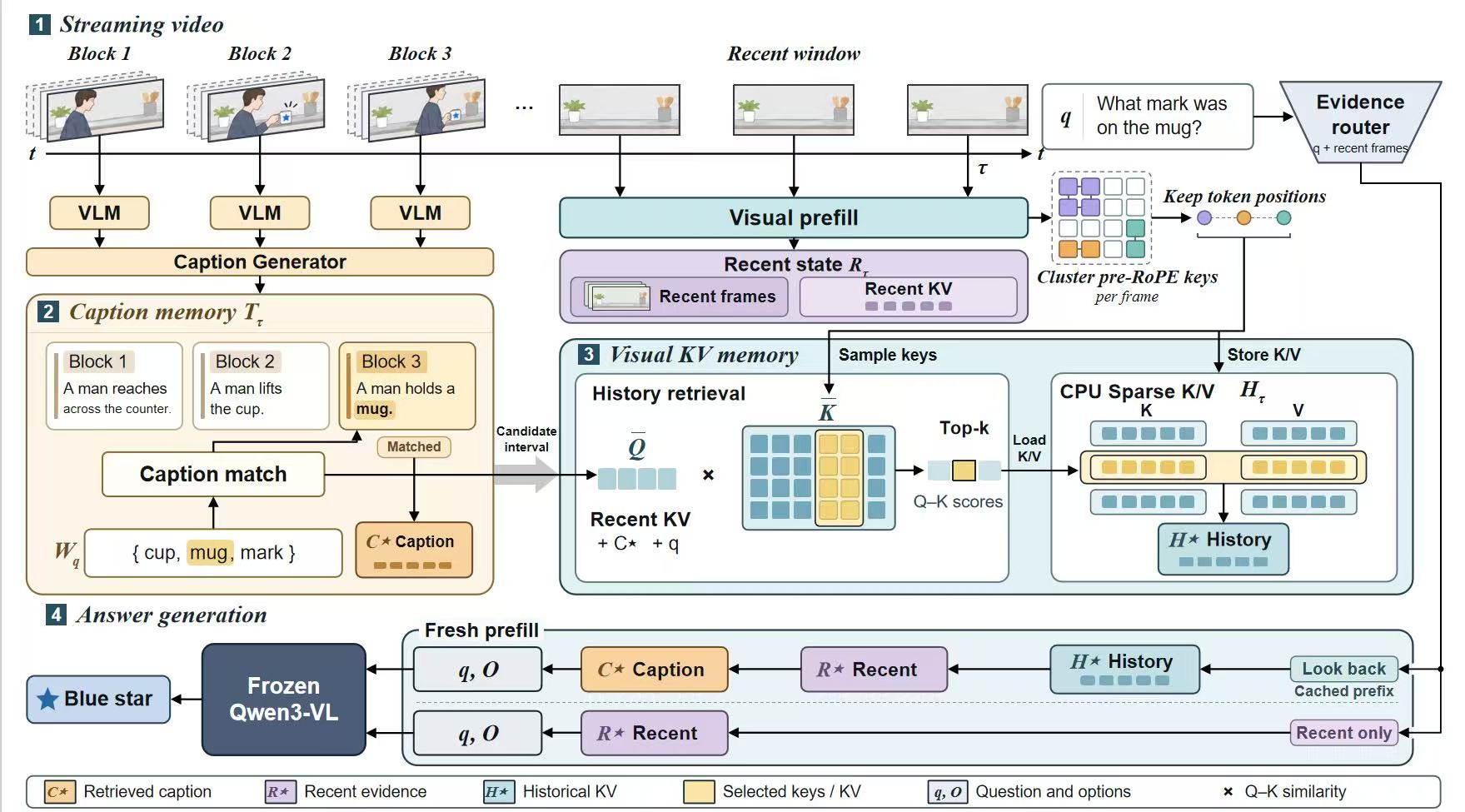}
\caption{\textbf{Overview of \method.} \textbf{(1) Streaming video:} As frames arrive, a frozen VLM performs visual prefill to maintain recent state $\mathcal{R}_\tau$, clusters pre-RoPE keys per frame to select representative token positions, and routes arriving queries $q$ at time $\tau$ based on $q$ and recent frames. \textbf{(2) Caption memory $\mathcal{T}_\tau$:} Periodic block captions are matched against query terms $W_q$ to retrieve relevant captions $\mathcal{C}^\star$ and bound candidate intervals. \textbf{(3) Visual KV memory:} Within candidate intervals, caption-conditioned pre-RoPE queries $\bar{Q}$ score GPU-indexed keys $\bar{K}$ to load top-$k$ sparse K/V states $\mathcal{H}^\star$ from the CPU archive $\mathcal{H}_\tau$. \textbf{(4) Answer generation:} Queries either reuse $\mathcal{H}^\star$ with original streaming mRoPE coordinates as a cached prefix ahead of $(\mathcal{R}^\star, \mathcal{C}^\star, q, \mathcal{O})$, or answer directly from $(\mathcal{R}^\star, q, \mathcal{O})$ on the recent-only path.}
\label{fig:overview}
\end{figure*}

\method decouples question-agnostic streaming ingestion from question-dependent inference into two stages (\cref{fig:overview}). In \textbf{Stage I (Dual-Memory Accumulation)}, as frames arrive continuously, a single frozen vision-language model maintains a sliding recent buffer $\mathcal{R}_\tau$ while accumulating periodic timestamped captions $\mathcal{T}_\tau$ and layer-wise sparse visual KV states $\mathcal{H}_\tau$. In \textbf{Stage II (Progressive Query-Time Routing and Reuse)}, when a question $q$ arrives at time $\tau$, the model executes three sequential steps: on-demand memory routing (Step 1), coarse-to-fine dual-memory retrieval (Step 2), and original-coordinate KV prefix reuse with suffix-aligned joint reasoning (Step 3).

\subsection{Problem Formulation and Streaming State Space}
\label{sec:task}

Let the input be a causally arriving stream of video frames $\{(I_i, t_i)\}_{i=1}^{n}$, where $I_i$ denotes the $i$-th image frame, $t_i \in \R_{\ge 0}$ is its strictly increasing arrival timestamp ($t_1 < t_2 < \dots < t_n$), and $n$ is the number of observed frames up to the present. A natural-language question $q$ accompanied by candidate options $\mathcal{O}$ arrives at an arbitrary query time $\tau$. Under the streaming causality constraint, the model at time $\tau$ may access only frames satisfying $t_i \le \tau$ and memory states finalized by $\tau$. Specifically, \method maintains three online states: a recent visual buffer $\mathcal{R}_\tau$, a timestamped caption memory $\mathcal{T}_\tau$, and a sparse visual KV archive $\mathcal{H}_\tau$. Upon arrival of frame $I_i$ ($t_i \le \tau$), a frozen VLM parameterized by $\theta$ computes its visual and decoder representations $e_i = E_\theta(I_i)$ and updates all three states via question-agnostic operators $(U_R, U_T, U_H)$:
\begin{equation}
\begin{aligned}
e_i &= E_\theta(I_i), \quad \mathcal{R}_i = U_R(\mathcal{R}_{i-1}, e_i), \\
\mathcal{T}_i &= U_T(\mathcal{T}_{i-1}, e_i), \quad \mathcal{H}_i = U_H(\mathcal{H}_{i-1}, e_i),
\end{aligned}
\label{eq:state_update}
\end{equation}
where $(\mathcal{R}_i, \mathcal{T}_i, \mathcal{H}_i)$ denote the states after ingesting $I_i$, and $(\mathcal{R}_\tau, \mathcal{T}_\tau, \mathcal{H}_\tau)$ denote the latest states at query time $\tau$. Because $U_R$, $U_T$, and $U_H$ receive neither $q$ nor $\mathcal{O}$, both memories are constructed online without prior knowledge of future questions. All ingestion, routing, retrieval, and answering operations share the same frozen parameters $\theta$, requiring neither fine-tuning nor external retrievers.

\subsection{Stage I: Question-Agnostic Dual-Memory Accumulation}
\label{sec:memory}

Future questions may target either cross-interval event semantics or localized visual attributes omitted from generic descriptions. Stage I therefore maintains a short-term buffer alongside complementary text and decoder-state archives.

\paragraph{Streaming Encoding and Recent Visual Buffer $\mathcal{R}_\tau$}
For each incoming frame $I_i$, the vision encoder extracts visual features and retains the most recent $N_r$ frames in a sliding buffer $\mathcal{R}_\tau$. Conditioned on the local decoder context of immediately preceding frames, the language decoder performs streaming prefill on $I_i$, advancing a global multimodal rotary position embedding (mRoPE) temporal cursor $\rho_{\mathrm{next}} \in \mathbb{N}$ while maintaining the full decoder KV cache of the latest $N_r$ frames in GPU memory to support ongoing ingestion and query extraction.

\paragraph{Branch 1: Periodic Timestamped Caption Memory $\mathcal{T}_\tau$}
To construct a compact semantic event index, the stream is partitioned into non-overlapping blocks of period $P$ frames. Upon completion of the $b$-th block, the frozen VLM uniformly samples $N_s$ frames within the block and generates a concise description of visible entities, actions, and state transitions, yielding a structured caption entry $c_b = (s_b, e_b, y_b, p_b)$ with start timestamp $s_b$, end timestamp $e_b$, caption text $y_b$, and publication timestamp $p_b$. Published blocks remain immutable thereafter. To prevent temporal overlap with frames already covered by the recent buffer $\mathcal{R}_\tau$ and enforce strict causality, let $t_{\mathrm{cut}} = \min_{f \in \mathcal{R}_\tau} t_f$ denote the earliest timestamp in $\mathcal{R}_\tau$. The set of causal historical captions eligible for retrieval at query time $\tau$ is
\begin{equation}
\mathcal{T}^-_\tau = \{ c_b \in \mathcal{T}_\tau : e_b < t_{\mathrm{cut}},\ p_b \le \tau \}.
\label{eq:causal}
\end{equation}

\paragraph{Branch 2: Layer-Wise Sparse Visual KV Memory $\mathcal{H}_\tau$}
Let $L$ be the number of decoder layers. After streaming prefill of frame $I_i$, layer $\ell \in \{1, \dots, L\}$ produces full visual key and value tensors $K_i^{(\ell)}, V_i^{(\ell)} \in \R^{N_v \times H_{\mathrm{KV}} \times d}$, where $N_v$ is the number of visual token positions per frame, $H_{\mathrm{KV}}$ is the number of KV attention heads, and $d$ is the per-head dimension. Although $K_i^{(\ell)}$ already encodes the streaming mRoPE rotation at $t_i$ and can serve directly as a future cache prefix, archiving all $N_v$ positions across all $L$ layers scales poorly with stream duration.

To bound per-frame storage while preserving spatial diversity, we select a subset of evenly spaced internal decoder layers $\mathcal{L}_r \subset \{1, \dots, L\}$ and extract $L_2$-normalized key vectors prior to rotary position embedding (pre-RoPE keys). Concatenating these pre-RoPE keys across $\ell \in \mathcal{L}_r$ and all $H_{\mathrm{KV}}$ heads, we run K-means clustering over the $N_v$ token positions of frame $I_i$ and select cluster-representative indices by maximum cosine similarity, retaining a spatial index set $S_i \subset \{1, \dots, N_v\}$ of size $|S_i| \le m$ shared across all $L$ layers. Letting $B_i$ denote the $n_b$ visual block boundary positions of frame $I_i$ ($|B_i| = n_b$), each layer archives at most $m + n_b$ positions to CPU memory:
\begin{equation}
\widehat{K}_i^{(\ell)} = K_i^{(\ell)}[S_i \cup B_i], \quad
\widehat{V}_i^{(\ell)} = V_i^{(\ell)}[S_i \cup B_i].
\label{eq:sparse_kv}
\end{equation}
Here, pre-RoPE keys are used solely to determine the spatial indices $S_i$, whereas $\widehat{K}_i^{(\ell)}$ and $\widehat{V}_i^{(\ell)}$ are sliced directly from the post-RoPE streaming prefill states, preserving frame $I_i$'s original arrival mRoPE coordinates. For fast query-time frame ranking, we additionally sample $M_s$ positions uniformly from $S_i$ ($M_s \le |S_i|$) and retain only their $L_2$-normalized pre-RoPE keys $\bar{K}_{i,j}^{(\ell,h)} \in \R^d$ ($j \in \{1, \dots, M_s\}$, $\ell \in \mathcal{L}_r$, $h \in \{1, \dots, H_{\mathrm{KV}}\}$) on the GPU as a lightweight visual index.

\subsection{Stage II (Step 1): On-Demand Memory Routing}
\label{sec:routing}

Many streaming queries concern ongoing actions, current object layouts, or immediate transitions that are fully resolved within $\mathcal{R}_\tau$. Injecting retrieved historical context unconditionally into every query both increases latency and introduces interference from outdated states. When question $q$ arrives at time $\tau$, \method evaluates a binary routing gate $g_\theta(q, \mathcal{R}_\tau) \in \{0, 1\}$ before exposing candidate options $\mathcal{O}$. The frozen VLM parses the temporal target of $q$ and checks whether the required entities and visual evidence are already visible in $\mathcal{R}_\tau$. When $q$ targets the present view or $\mathcal{R}_\tau$ already contains sufficient evidence, the router outputs $g_\theta(q, \mathcal{R}_\tau) = 0$; the system bypasses historical retrieval and answers directly from $N_r^\star \le N_r$ recent frames selected from $\mathcal{R}_\tau$ according to the query's temporal span. Conversely, when $q$ refers to an earlier event or persistent attribute absent from $\mathcal{R}_\tau$, the router sets $g_\theta(q, \mathcal{R}_\tau) = 1$ and activates dual-memory retrieval.

\subsection{Stage II (Step 2): Coarse-to-Fine Dual-Memory Retrieval}
\label{sec:retrieval}

Given $g_\theta(q, \mathcal{R}_\tau) = 1$, \method narrows the long video stream to specific historical frames via caption interval localization followed by caption-conditioned pre-RoPE $Q\text{--}K$ scoring.

\paragraph{Caption Interval Localization}
We extract lemmatized, stop-word-filtered query terms $W_q$ from question $q$. Let the eligible historical caption set $\mathcal{T}_\tau^-$ in \cref{eq:causal} contain $B = |\mathcal{T}_\tau^-|$ blocks, with $W_b$ denoting the lexical term set of block $c_b$, $\mathrm{df}(w)$ the document frequency of term $w \in W_q$ across $\mathcal{T}_\tau^-$, and $a(w) \ge 1$ a salience weight emphasizing action-anchor terms in $q$. Block $c_b$ receives an inverse-document-frequency score
\begin{equation}
s_T(b) = \sum_{w \in W_q \cap W_b} \log\!\left(1 + \frac{B}{1 + \mathrm{df}(w)}\right) a(w).
\label{eq:caption_score}
\end{equation}
Ranking blocks in descending order of $s_T(b)$, we retain up to $K_c$ blocks with $s_T(b) > 0$ as the retrieved caption set $\mathcal{C}^\star$, which restricts candidate historical frames to the causal interval union
\begin{equation}
\mathcal{F}_q = \left\{ i : t_i < t_{\mathrm{cut}},\ \exists c_b \in \mathcal{C}^\star,\ s_b \le t_i \le e_b \right\}.
\label{eq:cand_frames}
\end{equation}
If $\mathcal{C}^\star = \emptyset$ (\ie, no historical block matches $W_q$), $\mathcal{F}_q$ is empty and inference falls back cleanly to the recent-only path. Because coarse localization relies only on event-level cues, periodic captions need not anticipate every fine-grained visual attribute queried later.

\paragraph{Caption-Conditioned Pre-RoPE $Q\text{--}K$ Retrieval}
To pinpoint frames within $\mathcal{F}_q$ that carry the queried visual detail, \method extracts visual search queries from the frozen backbone's internal attention states. Using the online recent KV cache as a temporary prefix, the model runs a generation-free forward pass over $(\mathcal{C}^\star, q)$ and discards the temporary suffix afterward. Conditioning on $\mathcal{C}^\star$ supplies event context, while pooling is restricted to token positions $u$ of question $q$ with non-negative content weights $w_u \ge 0$ (falling back to uniform weights $w_u = 1$ across all tokens of $q$ if no content token qualifies, ensuring $\sum_u w_u > 0$). Let $Q_{u,g}^{(\ell)} \in \R^d$ denote the pre-RoPE query vector at retrieval layer $\ell \in \mathcal{L}_r$ and query head $g$. Under grouped-query attention (GQA), letting $\mathcal{G}_h$ be the group of query heads sharing KV head $h \in \{1, \dots, H_{\mathrm{KV}}\}$, we average within $\mathcal{G}_h$, pool across question tokens, and apply $L_2$ normalization (with numerical floor $\varepsilon > 0$):
\begin{equation}
\begin{aligned}
\widetilde{Q}^{(\ell,h)} &= \frac{\sum_u w_u \left( \frac{1}{|\mathcal{G}_h|} \sum_{g \in \mathcal{G}_h} Q_{u,g}^{(\ell)} \right)}{\sum_u w_u}, \\
\bar{Q}^{(\ell,h)} &= \frac{\widetilde{Q}^{(\ell,h)}}{\max\!\big(\|\widetilde{Q}^{(\ell,h)}\|_2,\, \varepsilon\big)}.
\end{aligned}
\label{eq:query_pool}
\end{equation}

Because both $\bar{Q}^{(\ell,h)}$ and the GPU-resident index keys $\bar{K}_{i,j}^{(\ell,h)}$ lie in the position-invariant pre-RoPE space, their inner product measures cross-modal semantic alignment unaffected by the temporal distance between $t_i$ and $\tau$. For each candidate frame $i \in \mathcal{F}_q$ and indexed position $j \in \{1, \dots, M_s\}$, we average similarity across $\mathcal{L}_r$ and $H_{\mathrm{KV}}$ and aggregate the top-$r$ positions ($1 \le r \le M_s$) to capture localized target regions:
\begin{equation}
\begin{aligned}
a_{i,j} &= \frac{1}{|\mathcal{L}_r| H_{\mathrm{KV}}} \sum_{\ell \in \mathcal{L}_r} \sum_{h=1}^{H_{\mathrm{KV}}}
\big\langle \bar{K}_{i,j}^{(\ell,h)},\, \bar{Q}^{(\ell,h)} \big\rangle, \\
s_H(i) &= \operatorname{Mean}\!\left( \mathrm{Top\text{-}}r_{j \in \{1, \dots, M_s\}} a_{i,j} \right).
\end{aligned}
\label{eq:frame_score}
\end{equation}
The top-$k$ frames by $s_H(i)$ are selected and reordered by ascending timestamp $t_i$ to form $\mathcal{H}^\star$ ($|\mathcal{H}^\star| \le k$).

\subsection{Stage II (Step 3): Original-Coordinate Prefix Reuse and Joint Reasoning}
\label{sec:answer}

\begin{table*}[!tp]
\centering
\caption{\textbf{Main results on OVO-Bench (\%).} Real-Time, Backward, and Forward report unweighted task means (Avg.) within each group, and Overall gives equal weight to the three group means~\cite{ovo}. Best scores are in \textbf{bold} and second-best scores are \underline{underlined}; Human Agents denotes human performance.}
\label{tab:ovo}
\begingroup
\setlength{\tabcolsep}{2.7pt}
\renewcommand{\arraystretch}{1.02}
\resizebox{\textwidth}{!}{%
\begin{tabular}{lcc|rrrrrrr|rrrr|rrrr|r}
\toprule
\multirow{2}{*}{\textbf{Model}} & \multirow{2}{*}{\textbf{Size}} & \multirow{2}{*}{\textbf{\#Frames}}
& \multicolumn{7}{c|}{\textbf{Real-Time}} & \multicolumn{4}{c|}{\textbf{Backward}}
& \multicolumn{4}{c|}{\textbf{Forward}} & \multirow{2}{*}{\textbf{Overall}}\\
\cmidrule(lr){4-10}\cmidrule(lr){11-14}\cmidrule(lr){15-18}
& & & OCR & ACR & ATR & STU & FPD & OJR & Avg.
& EPM & ASI & HLD & Avg. & REC & SSR & CRR & Avg. & \\
\midrule
\rowcolor{gray!10}
\textbf{Human Agents} & \pending & \pending & 94.0 & 92.6 & 94.8 & 92.7 & 91.1 & 94.0 & 93.2 & 92.6 & 93.0 & 91.4 & 92.3 & 95.5 & 89.7 & 93.6 & 92.9 & 92.8\\
\midrule
\rowcolor{gray!15}
\multicolumn{19}{c}{\textsc{Proprietary Models}}\\
\midrule
GPT-4o~\cite{gpt4o} & \pending & 64 & 69.8 & 64.2 & 71.6 & 51.1 & 70.3 & 59.8 & 64.5 & 57.9 & \underline{75.7} & 48.7 & 60.8 & 27.6 & 73.2 & 59.4 & 53.4 & 59.5\\
Gemini 1.5 Pro~\cite{gemini15} & \pending & 1 fps & 85.9 & 67.0 & 79.3 & 58.4 & 63.4 & 62.0 & 69.3 & \underline{58.6} & \textbf{76.4} & 52.6 & 62.5 & 35.5 & \underline{74.2} & 61.7 & 57.2 & 63.0\\
\midrule
\rowcolor{gray!15}
\multicolumn{19}{c}{\textsc{Open-source Offline Models}}\\
\midrule
LongVU~\cite{longvu} & 7B & 1 fps & 53.7 & 53.2 & 62.9 & 47.8 & 68.3 & 59.8 & 57.6 & 40.7 & 59.5 & 4.8 & 35.0 & 12.2 & 69.5 & 60.8 & 47.5 & 46.7\\
LLaVA-OV~\cite{llavaov} & 7B & 64 & 66.4 & 57.8 & 73.3 & 53.4 & 71.3 & 62.0 & 64.0 & 54.2 & 55.4 & 21.5 & 43.7 & 25.6 & 67.1 & 58.8 & 50.5 & 52.7\\
LLaVA-Video~\cite{llavavideo} & 7B & 64 & 69.1 & 58.7 & 68.8 & 49.4 & 74.3 & 59.8 & 63.5 & 56.2 & 57.4 & 7.5 & 40.4 & 34.1 & 70.0 & 60.4 & 54.8 & 52.9\\
Qwen2-VL~\cite{qwen2vl} & 72B & 64 & 65.8 & 60.6 & 69.8 & 51.7 & 69.3 & 54.4 & 61.9 & 52.5 & 60.8 & 57.5 & 57.0 & \underline{38.8} & 64.1 & 45.0 & 49.3 & 56.3\\
\midrule
\rowcolor{gray!15}
\multicolumn{19}{c}{\textsc{Open-source Online Models}}\\
\midrule
VideoLLM-online~\cite{chen2024videollmonline} & 8B & 2 fps & 8.1 & 23.9 & 12.1 & 14.0 & 45.5 & 21.2 & 20.8 & 22.2 & 18.8 & 12.2 & 17.7 & \pending & \pending & \pending & \pending & \pending\\
Dispider~\cite{qian2025dispider} & 8B & 1 fps & 57.7 & 49.5 & 62.1 & 44.9 & 61.4 & 51.6 & 54.6 & 48.5 & 55.4 & 4.3 & 36.1 & 18.1 & 37.4 & 48.8 & 34.7 & 41.8\\
TimeChatOnline~\cite{timechatonline} & 7B & 1 fps & 75.2 & 46.8 & 70.7 & 47.8 & 69.3 & 61.4 & 61.9 & 55.9 & 59.5 & 9.7 & 41.7 & 31.6 & 38.5 & 40.0 & 36.7 & 46.7\\
StreamForest~\cite{streamforest} & 7B & 1 fps & 68.5 & 53.2 & 71.6 & 47.8 & 65.4 & 60.9 & 61.2 & \textbf{58.9} & 64.9 & 32.3 & 52.0 & 32.8 & 70.6 & 57.1 & 52.5 & 55.6\\
Streamo~\cite{streamo} & 7B & 1 fps & 77.2 & 66.1 & 76.7 & 45.5 & 66.3 & 72.8 & 67.4 & 55.6 & 58.1 & 33.9 & 49.2 & 30.8 & 57.6 & \textbf{82.5} & 57.0 & 57.9\\
FluxMem~\cite{xie2026fluxmem} & 7B & 1 fps & 81.2 & 59.6 & 70.7 & 53.4 & 75.2 & 63.0 & 67.2 & \pending & \pending & \pending & \pending & \pending & \pending & \pending & \pending & 53.3\\
FlexMem (MemIndex)~\cite{flexmem} & 7B & 1 fps & \pending & \pending & \pending & \pending & \pending & \pending & \pending & 57.6 & 54.1 & 49.5 & 54.4 & \pending & \pending & \pending & \pending & \pending\\
\midrule
\rowcolor{gray!15}
\multicolumn{19}{c}{\textsc{Open-source Online Models (Qwen2.5-VL)}~\cite{qwen25vl}}\\
\midrule
Qwen2.5-VL + SimpleStream (4f)~\cite{simplestream} & 7B & 4 & 94.0 & 72.5 & 80.2 & 66.3 & \underline{76.2} & 79.3 & 78.1 & 53.2 & 62.2 & 40.9 & 52.1 & 19.3 & 65.2 & 41.7 & 42.1 & 57.4\\
Qwen2.5-VL + SimpleStream (8f)~\cite{simplestream} & 7B & 8 & \underline{95.3} & 68.8 & 80.2 & 62.9 & 74.3 & 82.1 & 77.3 & 52.2 & 62.2 & 36.0 & 50.1 & 19.2 & 66.0 & 43.3 & 42.8 & 56.7\\
Qwen2.5-VL + OASIS~\cite{liang2026oasis} & 7B & 2 fps & 85.2 & 72.5 & 66.4 & 52.2 & 67.3 & 64.7 & 68.1 & 51.9 & 58.8 & 48.9 & 53.2 & 22.8 & 34.0 & 40.0 & 32.3 & 51.2\\
Qwen2.5-VL + ReKV~\cite{rekv} & 7B & 0.5 fps & 71.8 & 55.0 & 67.2 & 46.1 & 63.4 & 56.0 & 59.9 & 48.8 & 63.5 & 26.3 & 46.2 & 29.7 & 59.1 & 43.3 & 44.0 & 50.1\\
\rowcolor{blue!6}
\textit{Qwen2.5-VL} + D-HSM (4f)~\cite{dhsm} & 7B & 1 fps & 94.0 & 70.7 & \textbf{86.2} & 66.9 & 75.3 & 81.0 & 79.0 & 52.9 & 63.5 & \textbf{72.0} & \underline{62.8} & 36.4 & 71.9 & 67.1 & 58.5 & \underline{66.8}\\
\rowcolor{blue!6}
\textit{Qwen2.5-VL} + D-HSM (8f)~\cite{dhsm} & 7B & 1 fps & \textbf{96.0} & 73.4 & 81.0 & 66.3 & 75.3 & 82.1 & 79.0 & 52.2 & 60.8 & 62.4 & 58.5 & 36.4 & \underline{74.2} & 67.1 & \underline{59.2} & 65.6\\
\rowcolor{blue!12}
\textbf{Qwen2.5-VL + \method} & \textbf{7B} & \textbf{1 fps} & 92.6 & 71.6 & 83.6 & 59.0 & 67.3 & 78.8 & 75.5 & 54.2 & 59.5 & 65.1 & 59.6 & \textbf{40.8} & 71.9 & 70.8 & \textbf{61.2} & 65.4\\
\midrule
\rowcolor{gray!15}
\multicolumn{19}{c}{\textsc{Open-source Online Models (Qwen3-VL)}~\cite{qwen3vl}}\\
\midrule
Qwen3-VL + SimpleStream (4f)~\cite{simplestream} & 8B & 4 & 93.3 & \textbf{83.5} & 82.8 & 65.7 & \textbf{78.2} & \textbf{84.8} & \underline{81.4} & 52.2 & 58.8 & 52.7 & 54.6 & 19.8 & 57.6 & 41.7 & 39.7 & 58.5\\
Qwen3-VL + SimpleStream (8f)~\cite{simplestream} & 8B & 8 & 93.3 & \underline{82.6} & 81.0 & 64.0 & 75.2 & 82.1 & 79.7 & 53.9 & 61.5 & 50.5 & 55.3 & 21.6 & 59.5 & 46.3 & 42.4 & 59.2\\
Qwen3-VL + OASIS~\cite{liang2026oasis} & 8B & 2 fps & 91.3 & 81.7 & 80.2 & 67.4 & 71.0 & 74.5 & 77.7 & 55.6 & 67.6 & 50.5 & 57.9 & 25.6 & 66.5 & 61.3 & 51.1 & 62.2\\
Qwen3-VL + ReKV~\cite{rekv} & 8B & 1 fps & 71.1 & 64.2 & 70.7 & 57.9 & 71.3 & 59.8 & 65.8 & 53.5 & 66.9 & 12.9 & 44.4 & 34.4 & 55.5 & 44.6 & 44.8 & 51.7\\
\rowcolor{blue!6}
\textit{Qwen3-VL} + D-HSM (4f)~\cite{dhsm} & 8B & 1 fps & 95.0 & \underline{82.6} & \underline{84.5} & \textbf{72.5} & 71.3 & \underline{83.7} & \textbf{81.6} & 54.6 & 62.2 & \underline{67.2} & 61.3 & 25.0 & 61.9 & \underline{74.6} & 53.8 & 65.6\\
\rowcolor{blue!6}
\textit{Qwen3-VL} + D-HSM (8f)~\cite{dhsm} & 8B & 1 fps & 94.0 & 81.7 & 80.2 & 67.4 & 72.3 & 81.5 & 79.5 & 55.2 & 65.5 & 62.4 & 61.1 & 24.9 & 64.7 & \underline{74.6} & 54.7 & 65.1\\
\rowcolor{blue!12}
\textbf{Qwen3-VL + \method} & \textbf{8B} & \textbf{1 fps} & 93.3 & \underline{82.6} & 83.6 & \underline{71.4} & 74.3 & \textbf{84.8} & \textbf{81.6} & 50.8 & 66.9 & \textbf{72.0} & \textbf{63.3} & 32.1 & \textbf{74.6} & 63.3 & 56.7 & \textbf{67.2}\\
\bottomrule
\end{tabular}%
}
\endgroup
\end{table*}

Given selected frame indices $\mathcal{H}^\star$ and retrieved captions $\mathcal{C}^\star$, \method loads the CPU-archived sparse KV tensors $\widehat{\mathcal{H}}^\star = \{(\widehat{K}_i^{(\ell)}, \widehat{V}_i^{(\ell)})\}_{i \in \mathcal{H}^\star, \ell=1}^{L}$ (comprising at most $k(m + n_b)$ historical token slots after the shared prompt header of length $n_{\mathrm{hdr}}$) onto the GPU in chronological order as an attention cache prefix. Because $\widehat{K}_i^{(\ell)}$ already stores the streaming mRoPE rotation assigned upon frame $I_i$'s arrival, $\widehat{\mathcal{H}}^\star$ is reused directly without historical ViT encoding, historical LLM prefill, or key re-rotation.

In parallel, the selected recent frames $\mathcal{R}_\tau^\star$, retrieved captions $\mathcal{C}^\star$, question $q$, and options $\mathcal{O}$ form the current suffix $\mathcal{X}_{\mathrm{suf}} = (\mathcal{R}_\tau^\star, \mathcal{C}^\star, q, \mathcal{O})$. Letting $P_{\mathrm{local}}$ denote the suffix's local three-axis mRoPE coordinates, we shift them past the latest online streaming position $\rho_{\mathrm{next}}$ (accounting for $n_{\mathrm{hdr}}$) so that all suffix tokens strictly follow every observed video frame in position space, and predict the highest-logit option $\hat{a} \in \mathcal{O}$ in a single forward pass $F_\theta$:
\begin{equation}
\begin{gathered}
P_{\mathrm{suf}} = P_{\mathrm{local}} + \rho_{\mathrm{next}} - n_{\mathrm{hdr}}, \\[2pt]
\hat{a} = F_\theta\!\Big(\underbrace{\widehat{\mathcal{H}}^\star}_{\text{sparse KV prefix}};\ \underbrace{\mathcal{X}_{\mathrm{suf}},\, P_{\mathrm{suf}}}_{\text{aligned current suffix}}\Big).
\end{gathered}
\label{eq:prefix_answer}
\end{equation}
Physical cache slots remain contiguous while mRoPE coordinates preserve true streaming temporal order, allowing the frozen VLM to combine archived fine-grained visual states, event captions, and recent frames within one forward evaluation.

\section{Experiments}
\label{sec:experiments}

We evaluate \method on two standard streaming video understanding benchmarks, OVO-Bench~\cite{ovo} and StreamingBench~\cite{streamingbench}, comparing against proprietary models, offline long-video models, dedicated online video models, and controlled streaming memory baselines under identical frozen backbones, followed by an analysis of memory footprint and query-time prefix complexity.

\begin{table*}[!tp]
\centering
\caption{\textbf{Main results on StreamingBench Real-Time Visual Understanding (RTVU, \%).} Overall reports question-weighted accuracy across the 10 RTVU tasks (2,500 questions)~\cite{streamingbench}. Within each model group, best scores are in \textbf{bold} and second-best scores are \underline{underlined}; Human Agents denotes human performance.}
\label{tab:streamingbench}
\begingroup
\setlength{\tabcolsep}{2.8pt}
\renewcommand{\arraystretch}{1.00}
\resizebox{\textwidth}{!}{%
\begin{tabular}{lcc|rrrrrrrrrr|r}
\toprule
\multirow{2}{*}{\textbf{Model}} & \multirow{2}{*}{\textbf{Size}} & \multirow{2}{*}{\textbf{\#Frames}} & \multicolumn{10}{c|}{\textbf{Real-Time Visual Understanding}} & \multirow{2}{*}{\textbf{Overall}} \\
\cmidrule(lr){4-13}
& & & OP & CR & CS & ATP & EU & TR & PR & SU & ACP & CT & \\
\midrule
\rowcolor{gray!10}
\textbf{Human Agents} & \pending & \pending & 89.5 & 92.0 & 93.6 & 91.5 & 95.7 & 92.5 & 88.0 & 88.8 & 89.7 & 91.3 & 91.5 \\
\midrule
\rowcolor{gray!15}
\multicolumn{14}{c}{\textsc{Proprietary Models}} \\
\midrule
GPT-4o~\cite{gpt4o} & \pending & 64 & \underline{77.1} & \textbf{80.5} & \textbf{83.9} & \underline{76.5} & \underline{70.2} & \underline{83.8} & \underline{66.7} & \underline{62.2} & \underline{69.1} & \textbf{49.2} & \underline{73.3} \\
Gemini 1.5 Pro~\cite{gemini15} & \pending & 1 fps & \textbf{79.0} & \textbf{80.5} & \underline{83.5} & \textbf{79.7} & \textbf{80.0} & \textbf{84.7} & \textbf{77.8} & \textbf{64.2} & \textbf{72.0} & \underline{48.7} & \textbf{75.7} \\
\midrule
\rowcolor{gray!15}
\multicolumn{14}{c}{\textsc{Open-source Online Models}} \\
\midrule
VideoLLM-online~\cite{chen2024videollmonline} & 8B & 2 fps & 39.1 & 40.1 & 34.5 & 31.1 & 46.0 & 32.4 & 31.5 & 34.2 & 42.5 & 27.9 & 36.0 \\
Dispider~\cite{qian2025dispider} & 8B & 1 fps & 74.9 & 75.5 & 74.1 & 73.1 & 74.4 & 59.9 & 76.1 & 62.9 & 62.2 & 45.8 & 67.6 \\
TimeChatOnline~\cite{timechatonline} & 7B & 1 fps & \underline{80.2} & \underline{82.0} & 79.5 & 83.3 & 76.1 & \underline{78.5} & \underline{78.7} & 64.6 & \underline{69.6} & \textbf{58.0} & 75.4 \\
StreamForest~\cite{streamforest} & 7B & 1 fps & \textbf{83.1} & \textbf{82.8} & \textbf{82.7} & \underline{84.3} & \underline{77.5} & 78.2 & 76.9 & \textbf{69.1} & \textbf{75.6} & \underline{54.4} & \textbf{77.3} \\
Streamo~\cite{streamo} & 7B & 1 fps & \pending & \pending & \pending & \pending & \pending & \pending & \pending & \pending & \pending & \pending & \pending \\
FluxMem~\cite{xie2026fluxmem} & 7B & 1 fps & \underline{80.2} & 81.1 & \underline{81.4} & \textbf{85.3} & \textbf{78.0} & \textbf{83.8} & \textbf{80.6} & \underline{65.9} & \underline{69.6} & 52.1 & \underline{76.4} \\
FlexMem (MemIndex)~\cite{flexmem} & 7B & 1 fps & \pending & \pending & \pending & \pending & \pending & \pending & \pending & \pending & \pending & \pending & \pending \\
\midrule
\rowcolor{gray!15}
\multicolumn{14}{c}{\textsc{Open-source Online Models (Qwen2.5-VL)}~\cite{qwen25vl}} \\
\midrule
Qwen2.5-VL + ReKV~\cite{rekv} & 7B & 0.5 fps & \pending & \pending & \pending & \pending & \pending & \pending & \pending & \pending & \pending & \pending & \pending \\
Qwen2.5-VL + OASIS~\cite{liang2026oasis} & 7B & 2 fps & \pending & \pending & \pending & \pending & \pending & \pending & \pending & \pending & \pending & \pending & 70.6 \\
Qwen2.5-VL + SimpleStream (8f)~\cite{simplestream} & 7B & 8 & \underline{86.9} & 70.3 & \underline{95.3} & 87.6 & \underline{78.3} & \underline{94.1} & \underline{84.3} & 79.3 & \textbf{81.3} & 43.5 & 82.6 \\
Qwen2.5-VL + SimpleStream (4f)~\cite{simplestream} & 7B & 4 & 85.3 & \underline{71.9} & 91.2 & \underline{88.2} & 77.0 & 91.0 & 78.7 & 78.0 & 79.3 & 42.0 & 80.7 \\
\rowcolor{blue!5}
\textit{Qwen2.5-VL} + D-HSM (8f)~\cite{dhsm} & 7B & 1 fps & 84.5 & 70.3 & 95.0 & 86.6 & \textbf{78.9} & 90.7 & 79.6 & \textbf{82.1} & 80.2 & \textbf{59.6} & \underline{82.8} \\
\rowcolor{blue!5}
\textit{Qwen2.5-VL} + D-HSM (4f)~\cite{dhsm} & 7B & 1 fps & 83.9 & 69.5 & 88.6 & 85.9 & 75.2 & 89.7 & \textbf{86.1} & 78.5 & 79.0 & \underline{59.1} & 81.2 \\
\rowcolor{blue!12}
\textbf{Qwen2.5-VL + \method} & \textbf{7B} & \textbf{1 fps} & \textbf{87.3} & \textbf{72.7} & \textbf{96.2} & \textbf{89.7} & 78.0 & \textbf{95.0} & 82.4 & \underline{80.9} & \underline{81.0} & 44.7 & \textbf{83.4} \\
\midrule
\rowcolor{gray!15}
\multicolumn{14}{c}{\textsc{Open-source Online Models (Qwen3-VL)}~\cite{qwen3vl}} \\
\midrule
Qwen3-VL + ReKV~\cite{rekv} & 8B & 1 fps & 75.6 & \underline{75.8} & 79.8 & 82.1 & 74.2 & 64.5 & 84.3 & 63.4 & 71.0 & 56.4 & 72.5 \\
Qwen3-VL + SimpleStream (4f)~\cite{simplestream} & 8B & 4 & 85.6 & 74.2 & 93.4 & 88.6 & 75.8 & 89.1 & 82.4 & 75.6 & 79.9 & 42.0 & 80.9 \\
Qwen3-VL + SimpleStream (8f)~\cite{simplestream} & 8B & 8 & \underline{87.5} & \textbf{76.6} & \textbf{94.0} & 89.2 & \underline{78.3} & \underline{92.5} & 85.2 & 74.8 & 81.0 & 43.0 & 82.3 \\
Qwen3-VL + OASIS~\cite{liang2026oasis} & 8B & 2 fps & \pending & \pending & \pending & \pending & \pending & \pending & \pending & \pending & \pending & \pending & 78.2 \\
\rowcolor{blue!5}
\textit{Qwen3-VL} + D-HSM (8f)~\cite{dhsm} & 8B & 1 fps & 87.2 & 71.9 & \underline{93.7} & \textbf{91.2} & 77.0 & 88.8 & \textbf{87.0} & \underline{77.6} & \textbf{81.6} & \underline{61.1} & \underline{83.5} \\
\rowcolor{blue!5}
\textit{Qwen3-VL} + D-HSM (4f)~\cite{dhsm} & 8B & 1 fps & 85.6 & 71.1 & 91.2 & 90.2 & 73.3 & 88.2 & 83.3 & \textbf{78.0} & 79.3 & \textbf{62.2} & 82.1 \\
\rowcolor{blue!12}
\textbf{Qwen3-VL + \method} & \textbf{8B} & \textbf{1 fps} & \textbf{88.9} & 69.5 & \textbf{94.0} & \underline{90.7} & \textbf{79.9} & \textbf{93.5} & \underline{86.1} & 77.2 & \underline{81.5} & 55.9 & \textbf{84.0} \\
\bottomrule
\end{tabular}%
}
\endgroup
\end{table*}

\subsection{Experimental Setup}
\label{sec:setup}

\paragraph{Datasets and Causal Evaluation Protocol}
\textbf{OVO-Bench}~\cite{ovo} comprises 12 streaming video question-answering tasks grouped into three categories: \textit{Real-Time} visual perception (OCR, ACR, ATR, STU, FPD, and OJR; 6 tasks), \textit{Backward} tracing (EPM, ASI, and HLD; 3 tasks), and \textit{Forward} active responding (REC, SSR, and CRR; 3 tasks). \textbf{StreamingBench}~\cite{streamingbench} evaluates continuous video stream understanding; our main evaluation covers its core Real-Time Visual Understanding (RTVU) suite of 10 tasks totaling 2,500 questions (OP, CR, CS, ATP, EU, TR, PR, SU, ACP, and CT). All experiments enforce a strict 1\,fps causal streaming protocol: at query timestamp $\tau$, the model accesses only frames with $t_i \le \tau$ and memories finalized by $\tau$, answering each question independently without future-frame leakage.

\paragraph{Evaluation Metrics}
Following official protocols, OVO-Bench reports per-task accuracy, the unweighted mean within each task group (Avg.), and the unweighted mean across the three group averages (Overall). StreamingBench reports per-task accuracy across the 10 RTVU tasks and question-weighted overall accuracy (Overall).

\paragraph{Baselines}
Beyond proprietary models (GPT-4o~\cite{gpt4o}, Gemini 1.5 Pro~\cite{gemini15}), open-source offline long-video models (LongVU~\cite{longvu}, LLaVA-OV~\cite{llavaov}, LLaVA-Video~\cite{llavavideo}, Qwen2-VL~\cite{qwen2vl}), and specialized online models (VideoLLM-online~\cite{chen2024videollmonline}, Dispider~\cite{qian2025dispider}, TimeChatOnline~\cite{timechatonline}, StreamForest~\cite{streamforest}, Streamo~\cite{streamo}, FluxMem~\cite{xie2026fluxmem}, FlexMem~\cite{flexmem}), we evaluate four streaming memory paradigms under identical frozen Qwen2.5-VL-7B~\cite{qwen25vl} and Qwen3-VL-8B~\cite{qwen3vl} backbones to isolate memory design from backbone capacity. \textbf{SimpleStream (4f / 8f)}~\cite{simplestream} retains only the latest 4 or 8 frames as a sliding window. \textbf{OASIS}~\cite{liang2026oasis} combines online event summaries with on-demand retrieval of raw keyframes. \textbf{ReKV}~\cite{rekv} archives streaming visual KV caches and retrieves historical KV states globally without caption-interval localization. \textbf{D-HSM (4f / 8f)}~\cite{dhsm} organizes past observations into structured text memory and answers from retrieved text paired with 4 or 8 recent frames.

\paragraph{Implementation Details}
All stages share a single frozen VLM (Qwen2.5-VL-7B-Instruct or Qwen3-VL-8B-Instruct) without fine-tuning or external retrievers. The sliding recent buffer holds $N_r = 8$ frames (with streaming prefill conditioned on the preceding 2 frames), and recent-path routing adaptively selects $N_r^\star \in \{2, 4, 8\}$ frames by query span. Timestamped captions are generated every $P = 32$ frames from $N_s = 4$ uniformly sampled frames with a budget of up to 192 new tokens per block. Each frame caps visual tokens at $N_v = 768$. Using retrieval layers $\mathcal{L}_r = \{\lfloor L/4 \rfloor, \lfloor L/2 \rfloor, \lfloor 3L/4 \rfloor\}$, 8-cluster K-means (4 iterations) on normalized pre-RoPE keys selects up to $m = 128$ representative positions plus $n_b = 2$ boundary positions ($130$ positions/frame) for CPU archiving in BF16, while $M_s = 32$ sampled positions per frame are indexed on GPU in FP32. For coarse-to-fine retrieval, action-anchor terms use weight $a(w) = 1.5$ ($1.0$ otherwise) to select up to $K_c = 3$ positive caption blocks, within which top-$r$ position pooling ($r = 3$, $\varepsilon = 10^{-6}$) selects up to $k = 4$ historical frames ($520$ cached prefix positions). Experiments run on 8 NVIDIA H800 (80\,GB) GPUs with PyTorch 2.10 and FlashAttention.

\subsection{Main Benchmark Results}
\label{sec:main-results}

\paragraph{Results on OVO-Bench}
On OVO-Bench (\cref{tab:ovo}), \method with Qwen3-VL-8B achieves \textbf{81.6\%} on Real-Time, \textbf{63.3\%} on Backward, and \textbf{56.7\%} on Forward tasks, reaching \textbf{67.2\%} Overall and ranking first across all evaluated models. It exceeds proprietary models Gemini 1.5 Pro (63.0\%) and GPT-4o (59.5\%) as well as dedicated streaming models Streamo (57.9\%) and StreamForest (55.6\%). With Qwen2.5-VL-7B, \method likewise attains the highest Forward group accuracy in the table (\textbf{61.2\%}) and 65.4\% Overall. Controlled comparisons within the same backbone reveal three consistent findings.

First, on-demand memory routing resolves the tension between immediate perception and historical recall. Under Qwen3-VL, expanding SimpleStream's sliding window from 4 to 8 frames lifts Backward by only 0.7 points (54.6\% to 55.3\%) while lowering Real-Time by 1.7 points (81.4\% to 79.7\%) as redundant frames dilute attention over ongoing states. By invoking history only when recent observations are insufficient, \method retains peak Real-Time accuracy (\textbf{81.6\%}) while raising Backward by \textbf{+8.7} percentage points (54.6\% to \textbf{63.3\%}), Forward by \textbf{+17.0} points (39.7\% to \textbf{56.7\%}), and Overall by \textbf{+8.7} points (58.5\% to \textbf{67.2\%}), with pronounced gains on hallucination detection (HLD, +19.3) and action sequence identification (ASI, +8.1).

Second, coarse caption localization stabilizes long-horizon visual KV retrieval. Without caption boundaries or a recent-evidence gate, same-backbone ReKV searches over all historical frames and injects retrieved KV unconditionally; visually similar background frames degrade Qwen3-VL Backward accuracy to 44.4\% (12.9\% on HLD) and pull Real-Time down to 65.8\%. Restricting pre-RoPE $Q\text{--}K$ scoring to matched caption intervals lifts Overall accuracy over ReKV by \textbf{+15.3} points on Qwen2.5-VL and \textbf{+15.5} points on Qwen3-VL (+18.9 points on Backward and +59.1 points on HLD under Qwen3-VL).

Third, archived sparse visual KV states recover fine-grained cues missed by text-only memory. Compared with same-backbone D-HSM (4f / 8f) and the text-plus-keyframe baseline OASIS on Qwen3-VL, \method matches or exceeds Real-Time accuracy (81.6\% \vs 81.6\%, 79.5\%, and 77.7\%) while outperforming D-HSM by \textbf{+2.0} to \textbf{+2.2} points on Backward (\textbf{63.3\%} \vs 61.3\% and 61.1\%), \textbf{+2.9} and \textbf{+2.0} points on Forward, and \textbf{+1.6} and \textbf{+2.1} points Overall (\textbf{67.2\%} \vs 65.6\% and 65.1\%). When queries target visual attributes omitted during question-agnostic captioning, the reused sparse KV prefix supplies direct decoder-level evidence.

\paragraph{Results on StreamingBench}
On the 10 RTVU tasks of StreamingBench (\cref{tab:streamingbench}), \method achieves the highest Overall accuracy in both backbone groups, reaching \textbf{83.4\%} on Qwen2.5-VL-7B and \textbf{84.0\%} on Qwen3-VL-8B, ahead of Gemini 1.5 Pro (75.7\%), GPT-4o (73.3\%), StreamForest (77.3\%), and FluxMem (76.4\%). Within the Qwen3-VL-8B group, \method surpasses D-HSM (8f / 4f), SimpleStream (8f / 4f), OASIS, and ReKV by \textbf{+0.5}, \textbf{+1.9}, \textbf{+1.7}, \textbf{+3.1}, \textbf{+5.8}, and \textbf{+11.5} percentage points, respectively, ranking first on Object Perception (OP, \textbf{88.9\%}), Clip Summarization (CS, \textbf{94.0\%}), Event Understanding (EU, \textbf{79.9\%}), and Text Recognition (TR, \textbf{93.5\%}), while also leading five tasks (OP, CR, CS, ATP, and TR) under Qwen2.5-VL-7B. Gains on EU (+2.9 points over D-HSM 8f) and TR (+4.7 points) reflect tasks where coarse event boundaries and fine spatial-textual states are jointly needed.

\begin{table}[!tp]
\centering
\caption{\textbf{Per-frame visual state storage and query-time historical prefix budget on Qwen3-VL-8B~\cite{qwen3vl}.} The CPU archive stores BF16 K/V across all $L=36$ layers; the GPU index stores FP32 pre-RoPE keys across $|\mathcal{L}_r|=3$ layers.}
\label{tab:storage}
\begingroup
\footnotesize
\setlength{\tabcolsep}{3.2pt}
\renewcommand{\arraystretch}{1.04}
\begin{tabularx}{\columnwidth}{Yrr}
\toprule
\textbf{Visual Memory Representation} & \textbf{Positions} & \textbf{Size (Ratio)}\\
\midrule
Full Visual KV (36 layers, BF16) & 768 / frame & 108.00 MiB ($1.0\times$)\\
\rowcolor{blue!8}
\textbf{Sparse KV Archive (CPU, BF16)} & \textbf{130 / frame} & \textbf{18.28 MiB ($5.9\times$)}\\
\rowcolor{blue!8}
\textbf{Pre-RoPE Index (GPU, FP32)} & \textbf{32 / frame} & \textbf{0.38 MiB ($288\times$)}\\
\midrule
\textbf{Historical Budget (4 frames)} & \textbf{Fresh Prefill} & \textbf{Cached Prefix}\\
\midrule
Raw Frames (ViT + LLM) & 3,072 tokens & 0 pos (0 MiB)\\
\rowcolor{blue!8}
\textbf{\method Prefix Reuse (Ours)} & \textbf{0 tokens} & \textbf{520 pos (73.1 MiB)}\\
\bottomrule
\end{tabularx}
\endgroup
\end{table}

\subsection{Memory Footprint and Prefix Budget}
\label{sec:cost}

For a decoder with $L$ layers, $H_{\mathrm{KV}}$ KV heads, head dimension $d$, element size $s$ bytes, and $m + n_b$ retained positions per frame, archiving sparse K/V tensors requires
\begin{equation}
M_{\mathrm{frame}} = 2 L H_{\mathrm{KV}} (m + n_b) d s.
\label{eq:capacity}
\end{equation}
On Qwen3-VL-8B-Instruct ($L = 36$, $H_{\mathrm{KV}} = 8$, $d = 128$, BF16 $s = 2$), full visual KV across $N_v = 768$ positions takes $108.00$\,MiB/frame (\cref{tab:storage}). Pre-RoPE clustering to $m + n_b = 130$ positions cuts the CPU archive to \textbf{18.28\,MiB}/frame ($5.9\times$ compression), while the GPU pre-RoPE index ($M_s = 32$ positions across $|\mathcal{L}_r| = 3$ layers in FP32) takes \textbf{0.38\,MiB}/frame ($288\times$ smaller; $0.19$\,MiB or $576\times$ in BF16), or ${\sim}1.32$\,GiB for an hour at 1\,fps.

At query time, retrieving $k = 4$ raw frames requires ViT re-encoding and fresh prefill over $3{,}072$ historical visual tokens, whereas \method transfers at most $520$ cached sparse KV positions ($73.1$\,MiB) as a bounded prefix with zero fresh historical visual prefill tokens. On-demand routing invokes historical retrieval on only \textbf{13.4\%} of OVO-Bench and \textbf{6.1\%} of StreamingBench visual queries, keeping the remaining queries on the compact recent window.

\section{Limitations and Conclusion}
\label{sec:conclusion}

\paragraph{Limitations and Future Work}
While \method bounds the query-time historical KV prefix to at most $k(m + n_b)$ positions, the CPU archive and GPU index grow linearly with stream length; adding redundancy- or salience-guided eviction to enforce a fixed memory ceiling on multi-hour streams is a natural extension. In addition, because fine KV ranking is restricted to matched caption intervals $\mathcal{F}_q$, transient visual events occurring entirely between the $N_s$ sampled frames of a period-$P$ block may escape coarse recall, motivating adaptive sampling or audio event cues.

\paragraph{Conclusion}
We introduced \method, a training-free dual-memory framework for streaming video understanding using a single frozen VLM. By coupling on-demand recent routing, caption-interval coarse localization, caption-conditioned pre-RoPE $Q\text{--}K$ frame retrieval, and original-coordinate sparse KV prefix reuse, \method achieves leading accuracy on OVO-Bench and StreamingBench while compressing visual KV storage by $5.9\times$ without query-time historical image re-encoding.

\clearpage
{\small
\bibliographystyle{ieeenat_fullname}
\bibliography{main}

\begin{thebibliography}{33}
\providecommand{\natexlab}[1]{#1}
\providecommand{\url}[1]{\texttt{#1}}
\expandafter\ifx\csname urlstyle\endcsname\relax
  \providecommand{\doi}[1]{doi: #1}\else
  \providecommand{\doi}{doi: \begingroup \urlstyle{rm}\Url}\fi

\bibitem[Bai et~al.(2025{\natexlab{a}})Bai, Cai, Chen, et~al.]{qwen3vl}
Shuai Bai, Yuxuan Cai, Ruizhe Chen, et~al.
\newblock {Qwen3-VL} technical report.
\newblock \emph{arXiv preprint arXiv:2511.21631}, 2025{\natexlab{a}}.

\bibitem[Bai et~al.(2025{\natexlab{b}})Bai, Chen, Liu, et~al.]{qwen25vl}
Shuai Bai, Keqin Chen, Xuejing Liu, et~al.
\newblock {Qwen2.5-VL} technical report.
\newblock \emph{arXiv preprint arXiv:2502.13923}, 2025{\natexlab{b}}.

\bibitem[Chatterjee et~al.(2025)Chatterjee, Remelli, Song, et~al.]{chatterjee2025providellm}
Dibyadip Chatterjee, Edoardo Remelli, Yale Song, et~al.
\newblock Streaming {VideoLLMs} for real-time procedural video understanding.
\newblock In \emph{Proceedings of the IEEE/CVF International Conference on Computer Vision (ICCV)}, 2025.

\bibitem[Chen et~al.(2024)Chen, Lv, Wu, et~al.]{chen2024videollmonline}
Joya Chen, Zhaoyang Lv, Shiwei Wu, et~al.
\newblock {VideoLLM-online}: Online video large language model for streaming video.
\newblock In \emph{Proceedings of the IEEE/CVF Conference on Computer Vision and Pattern Recognition (CVPR)}, 2024.

\bibitem[Chen et~al.(2026)Chen, Zhang, Wu, et~al.]{flexmem}
Tao Chen, Kun Zhang, Qiong Wu, et~al.
\newblock Scaling the long video understanding of multimodal large language models via visual memory mechanism.
\newblock In \emph{Proceedings of the IEEE/CVF Conference on Computer Vision and Pattern Recognition (CVPR)}, 2026.

\bibitem[Di et~al.(2025)Di, Yu, Zhang, et~al.]{rekv}
Shangzhe Di, Zhelun Yu, Guanghao Zhang, et~al.
\newblock Streaming video question-answering with in-context video {KV}-cache retrieval.
\newblock In \emph{International Conference on Learning Representations (ICLR)}, 2025.

\bibitem[Ding et~al.(2025)Ding, Wu, Yang, et~al.]{ding2025streammind}
Xin Ding, Hao Wu, Yifan Yang, et~al.
\newblock {StreamMind}: Unlocking full frame rate streaming video dialogue through event-gated cognition.
\newblock In \emph{Proceedings of the IEEE/CVF International Conference on Computer Vision (ICCV)}, 2025.

\bibitem[{Gemini Team}(2024)]{gemini15}
{Gemini Team}.
\newblock Gemini 1.5: Unlocking multimodal understanding across millions of tokens of context.
\newblock \emph{arXiv preprint arXiv:2403.05530}, 2024.

\bibitem[Guo et~al.(2025)Guo, Mo, Nie, Xu, Xu, Yu, and Long]{guo2025tartvg}
Chaohong Guo, Xun Mo, Yongwei Nie, Xuemiao Xu, Chao Xu, Fei Yu, and Chengjiang Long.
\newblock {TAR-TVG}: Enhancing {LVLMs} with timestamp anchor-constrained reasoning for temporal video grounding.
\newblock \emph{arXiv preprint arXiv:2508.07683}, 2025.

\bibitem[Guo et~al.(2026{\natexlab{a}})Guo, He, Nie, Ma, Xu, and Long]{guo2026t2sgrid}
Chaohong Guo, Yihan He, Yongwei Nie, Fei Ma, Xuemiao Xu, and Chengjiang Long.
\newblock {T2SGrid}: Temporal-to-spatial gridification for video temporal grounding.
\newblock In \emph{Proceedings of the IEEE/CVF Conference on Computer Vision and Pattern Recognition (CVPR)}, 2026{\natexlab{a}}.

\bibitem[Guo et~al.(2026{\natexlab{b}})Guo, Mo, Nie, Ma, Xu, and Long]{guo2026tar}
Chaohong Guo, Xun Mo, Yongwei Nie, Fei Ma, Xuemiao Xu, and Chengjiang Long.
\newblock {TAR}: Temporal anchor-constrained reasoning for video temporal grounding.
\newblock In \emph{European Conference on Computer Vision (ECCV)}, pages 184--201, 2026{\natexlab{b}}.

\bibitem[He et~al.(2024)He, Li, Jang, et~al.]{he2024malmm}
Bo He, Hengduo Li, Young~Kyun Jang, et~al.
\newblock {MA-LMM}: Memory-augmented large multimodal model for long-term video understanding.
\newblock In \emph{Proceedings of the IEEE/CVF Conference on Computer Vision and Pattern Recognition (CVPR)}, 2024.

\bibitem[Jiang et~al.(2026)Jiang, Zhao, Xiao, et~al.]{dhsm}
Xinru Jiang, Lin Zhao, Xi Xiao, et~al.
\newblock Dynamic hub-and-spoke memory for streaming video understanding.
\newblock \emph{arXiv preprint arXiv:2608.30294}, 2026.

\bibitem[Li et~al.(2024)Li, Zhang, Guo, et~al.]{llavaov}
Bo Li, Yuanhan Zhang, Dong Guo, et~al.
\newblock {LLaVA-OneVision}: Easy visual task transfer.
\newblock \emph{arXiv preprint arXiv:2408.03326}, 2024.

\bibitem[Liang et~al.(2026)Liang, Li, Chen, et~al.]{liang2026oasis}
Zhijia Liang, Jiaming Li, Weikai Chen, et~al.
\newblock {OASIS}: On-demand hierarchical event memory for streaming video reasoning.
\newblock In \emph{Proceedings of the IEEE/CVF Conference on Computer Vision and Pattern Recognition (CVPR)}, 2026.

\bibitem[Lin et~al.(2024)Lin, Fang, Chen, et~al.]{streamingbench}
Junming Lin, Zheng Fang, Chi Chen, et~al.
\newblock {StreamingBench}: Assessing the gap for {MLLMs} to achieve streaming video understanding.
\newblock \emph{arXiv preprint arXiv:2411.03628}, 2024.

\bibitem[Ma et~al.(2025)Ma, Gou, Shi, et~al.]{ma2025drvideo}
Ziyu Ma, Chenhui Gou, Hengcan Shi, et~al.
\newblock {DrVideo}: Document retrieval based long video understanding.
\newblock In \emph{Proceedings of the IEEE/CVF Conference on Computer Vision and Pattern Recognition (CVPR)}, 2025.

\bibitem[Niu et~al.(2025)Niu, Li, Miao, et~al.]{ovo}
Junbo Niu, Yifei Li, Ziyang Miao, et~al.
\newblock {OVO-Bench}: How far is your video-{LLMs} from real-world online video understanding?
\newblock In \emph{Proceedings of the IEEE/CVF Conference on Computer Vision and Pattern Recognition (CVPR)}, 2025.

\bibitem[OpenAI(2024)]{gpt4o}
OpenAI.
\newblock {GPT-4o} system card.
\newblock \emph{arXiv preprint arXiv:2410.21276}, 2024.

\bibitem[Qian et~al.(2025)Qian, Ding, Dong, et~al.]{qian2025dispider}
Rui Qian, Shuangrui Ding, Xiaoyi Dong, et~al.
\newblock {Dispider}: Enabling video {LLMs} with active real-time interaction via disentangled perception, decision, and reaction.
\newblock In \emph{Proceedings of the IEEE/CVF Conference on Computer Vision and Pattern Recognition (CVPR)}, 2025.

\bibitem[Shen et~al.(2024)Shen, Xiong, Zhao, et~al.]{longvu}
Xiaoqian Shen, Yunyang Xiong, Changsheng Zhao, et~al.
\newblock {LongVU}: Spatiotemporal adaptive compression for long video-language understanding.
\newblock \emph{arXiv preprint arXiv:2410.17434}, 2024.

\bibitem[Shen et~al.(2026)Shen, Tian, Yang, and Liu]{simplestream}
Yujiao Shen, Shulin Tian, Jingkang Yang, and Ziwei Liu.
\newblock A simple baseline for streaming video understanding.
\newblock \emph{arXiv preprint arXiv:2604.02317}, 2026.

\bibitem[Wang et~al.(2025)Wang, Feng, Lai, et~al.]{wang2025streambridge}
Haibo Wang, Bo Feng, Zhengfeng Lai, et~al.
\newblock {StreamBridge}: Turning your offline video large language model into a proactive streaming assistant.
\newblock In \emph{Advances in Neural Information Processing Systems (NeurIPS)}, 2025.

\bibitem[Wang et~al.(2024)Wang, Bai, Tan, et~al.]{qwen2vl}
Peng Wang, Shuai Bai, Sinan Tan, et~al.
\newblock {Qwen2-VL}: Enhancing vision-language model's perception of the world at any resolution.
\newblock \emph{arXiv preprint arXiv:2409.12191}, 2024.

\bibitem[Xia et~al.(2025)Xia, Chen, Zhang, Sun, and Zhou]{streamo}
Jiaer Xia, Peixian Chen, Mengdan Zhang, Xing Sun, and Kaiyang Zhou.
\newblock Streaming video instruction tuning.
\newblock \emph{arXiv preprint arXiv:2512.21334}, 2025.

\bibitem[Xie et~al.(2026)Xie, He, Wang, et~al.]{xie2026fluxmem}
Yiweng Xie, Bo He, Junke Wang, et~al.
\newblock {FluxMem}: Adaptive hierarchical memory for streaming video understanding.
\newblock In \emph{Proceedings of the IEEE/CVF Conference on Computer Vision and Pattern Recognition (CVPR)}, 2026.

\bibitem[Xiong et~al.(2025)Xiong, Yang, Yu, et~al.]{xiong2025streamchat}
Haomiao Xiong, Zongxin Yang, Jiazuo Yu, et~al.
\newblock Streaming video understanding and multi-round interaction with memory-enhanced knowledge.
\newblock In \emph{International Conference on Learning Representations (ICLR)}, 2025.

\bibitem[Yang et~al.(2025)Yang, Zhao, Shukla, et~al.]{streammem}
Yanlai Yang, Zhuokai Zhao, Satya~Narayan Shukla, et~al.
\newblock {StreamMem}: Query-agnostic {KV} cache memory for streaming video understanding.
\newblock \emph{arXiv preprint arXiv:2508.15717}, 2025.

\bibitem[Yao et~al.(2025)Yao, Li, Wei, et~al.]{timechatonline}
Linli Yao, Yicheng Li, Yuancheng Wei, et~al.
\newblock {TimeChat-Online}: 80\% visual tokens are naturally redundant in streaming videos.
\newblock \emph{arXiv preprint arXiv:2504.17343}, 2025.

\bibitem[Zeng et~al.(2025)Zeng, Qiu, Zhang, et~al.]{streamforest}
Xiangyu Zeng, Kefan Qiu, Qingyu Zhang, et~al.
\newblock {StreamForest}: Efficient online video understanding with persistent event memory.
\newblock \emph{arXiv preprint arXiv:2509.24871}, 2025.

\bibitem[Zhang et~al.(2025)Zhang, Wang, Tang, et~al.]{zhang2025flashvstream}
Haoji Zhang, Yiqin Wang, Yansong Tang, et~al.
\newblock {Flash-VStream}: Efficient real-time understanding for long video streams.
\newblock In \emph{Proceedings of the IEEE/CVF International Conference on Computer Vision (ICCV)}, 2025.

\bibitem[Zhang et~al.(2026)Zhang, Yang, Wang, et~al.]{zhang2026querystream}
Kairui Zhang, Zhenyu Yang, Bing Wang, et~al.
\newblock {QueryStream}: Advancing streaming video understanding with query-aware pruning and proactive response.
\newblock In \emph{International Conference on Learning Representations (ICLR)}, 2026.

\bibitem[Zhang et~al.(2024)Zhang, Wu, Li, et~al.]{llavavideo}
Yuanhan Zhang, Jinming Wu, Wei Li, et~al.
\newblock {LLaVA-Video}: Video instruction tuning with synthetic data.
\newblock \emph{arXiv preprint arXiv:2410.02713}, 2024.

\end{thebibliography}
}

\end{document}